\documentclass[letterpaper]{article} 
\usepackage{aaai2027}  
\usepackage[hyphens]{url}  
\usepackage{graphicx} 
\usepackage{natbib}  
\usepackage{caption} 
\usepackage{booktabs}
\usepackage{amsmath,amssymb}
\usepackage{multirow}

\title{State--Readout Decoupling for Latent World Models}

\author{
    Xianxin Lai\textsuperscript{\rm 1},
    Ziyi Ding\textsuperscript{\rm 2},
    Weiyu Chen\textsuperscript{\rm 1},\\
    Xiao-Ping Zhang\textsuperscript{\rm 2},
    Jiayu Chen\textsuperscript{\rm 1,\rm 3}\corresponding
}

\affiliations{
    \textsuperscript{\rm 1}The University of Hong Kong\\
    \textsuperscript{\rm 2}Tsinghua Shenzhen International Graduate School, Tsinghua University\\
    \textsuperscript{\rm 3}INFIFORCE Intelligent Technology\\
    xianxin.lai@connect.hku.hk,
    dingzy25@mails.tsinghua.edu.cn,
    weiyuc@connect.hku.hk,\\
    xpzhang@ieee.org,
    jiayuc@hku.hk
}

\begin{document}
\maketitle

\begin{abstract}
Reconstruction-free latent world models commonly construct multi-step trajectories by recursively feeding each predicted latent into a one-step transition model. Because the same latent serves as both a predictor readout and the input to the next transition, prediction errors are directly returned to later dynamics. We propose State--Readout Decoupling (SRD), which reformulates rollout around a planning-horizon sequence of recurrent hidden states and reads out future latents from this sequence without reusing them as inputs to subsequent transitions. SRD therefore changes the native prediction object from a recursively constructed chain of latent predictions to a horizon-level hidden state trajectory. We realize this formulation with a matched hidden state rollout predictor: a GRU advances the hidden state sequence over the full action horizon, while a shared readout maps every hidden state to a planner-facing latent prediction under horizon-aligned supervision. Across LeWM and PLDM on four visual goal-reaching tasks, SRD achieves higher mean success in seven of eight backbone--task settings while using 53--58\% fewer predictor parameters and 44\% less evaluation time on average. In the long-horizon stress test, SRD's success advantage over autoregressive rollout widens from 8 to 32 percentage points; at the longest horizon, it reduces open-loop error by 17.2\% and evaluation time by 86.8\%.
\end{abstract}


\section{Introduction}

Reconstruction-free latent world models commonly construct a
multi-step rollout by recursively feeding each predicted latent into
the next transition. The same latent therefore serves two distinct
roles: it is exposed to the planner for supervision and goal
comparison, and it is reused as the state from which the following
prediction is generated. An inaccurate intermediate readout thus
changes the input to every subsequent transition. We refer to this
shared interface as \emph{state--readout coupling}.

This rollout pattern appears in latent world models that support
planning by predicting how compact visual representations evolve under
candidate actions. Such models have enabled recurrent simulation,
imagined control, search, and model-predictive control
\citep{ha2018worldmodels,hafner2019planet,hafner2020dreamer,
schrittwieser2020muzero,hafner2023dreamerv3,hansen2024tdmpc2,
finn2017visualforesight}. Recent reconstruction-free models, including
PLDM and LeWM, further support offline, reward-free, goal-conditioned
planning \citep{sobal2025pldm,maes2026lewm}.

\begin{figure*}[t]
\centering
\includegraphics[width=0.90\textwidth]{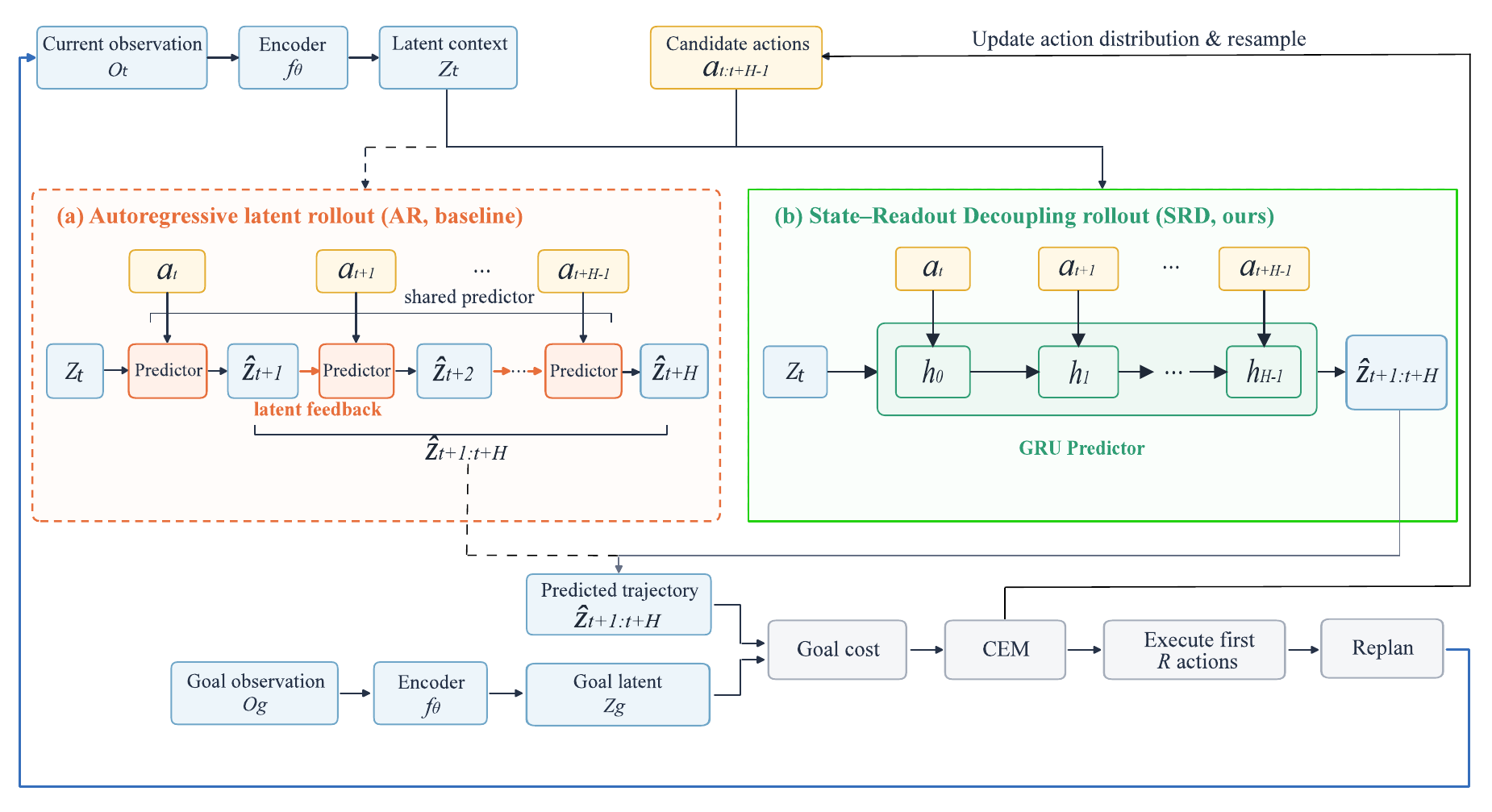}
\caption{
Comparison of the original autoregressive rollout and our SRD rollout.
SRD replaces AR as the sole rollout module, while all other components
of the goal-conditioned planning pipeline remain unchanged.
}
\label{fig:srd_method_overview}
\end{figure*}

Existing approaches mitigate multi-step degradation through
long-horizon latent supervision and auxiliary future-prediction
objectives
\citep{hafner2019planet,schwarzer2021spr,li2026rcaux}.
Figure~\ref{fig:srd_method_overview}(a) shows that extending
supervision can leave the autoregressive rollout interface unchanged:
each planner-facing latent prediction is still reused as the input to
the next transition. The rollout therefore remains a recursively
constructed chain of predicted latents with a direct latent readout
feedback path.

This observation motivates a different question:
\emph{what should be the native rollout object of a latent world model
over a planning horizon?} We propose \textbf{State--Readout Decoupling
(SRD)}, which organizes rollout around a planning-horizon trajectory
of recurrent hidden states. Figure~\ref{fig:srd_method_overview}(b) shows the corresponding SRD rollout. Starting from the current latent representation $z_t$, SRD initializes a recurrent hidden state and advances it through the
complete candidate action sequence. A shared readout maps each
post-action hidden state to a planner-facing latent prediction. These
predictions remain available for supervision and goal-conditioned
scoring but are never fed back into later transitions. The hidden state
therefore carries the rollout dynamics, whereas the latent predictions
serve only as planner-facing readouts.

SRD changes the native prediction object from a one-step latent
transition recursively composed at evaluation to a horizon-level
hidden state trajectory. We realize this formulation with a matched
hidden state rollout predictor: a GRU \citep{cho2014gru} advances the hidden state
sequence over the full action horizon, while a shared readout maps each
post-action state to the latent space of the original backbone.
Because this predictor natively produces one hidden state and one latent
readout for every action prefix, we supervise the complete readout
trajectory with a horizon-aligned objective. The hidden state trajectory is therefore the common object advanced by the recurrent predictor, mapped to planner-facing predictions, and trained across the complete horizon. The encoder architecture, target latent construction, goal representation, and
downstream planner remain unchanged.

We evaluate SRD with LeWM and PLDM on four visual goal-reaching tasks.
SRD improves success in seven of eight backbone--task settings while
reducing predictor parameters by 53--58\% and evaluation time by 44\%
on average. Under jointly increasing planning horizon and goal
distance, its success advantage over autoregressive rollout grows from
8 percentage points at $H=5$ to 32 points at $H=20$. Ablations further
separate the effects of multi-step supervision, recurrent architecture,
and the representation used as the rollout carrier. Our contributions
are:

\begin{enumerate}
\item We identify \textbf{state--readout coupling} as an explicit source of error feedback in autoregressive rollout for reconstruction-free latent world models.

\item We propose \textbf{SRD}, which separates the recurrent hidden
state from planner-facing latent readouts and realizes this interface
through an efficient horizon-level state rollout.

\item We characterize the resulting removal of latent readout feedback
and demonstrate improved long-horizon control, open-loop prediction,
and rollout efficiency across two latent world model backbones.
\end{enumerate}

\section{Related Work}

\paragraph{Latent world models for control.}
World models support planning and behavior learning by predicting
future task-relevant states under candidate actions \citep{silver2017predictron,oh2017vpn,gelada2019deepmdp,
hansen2022tdmpc}. Early recurrent
world models maintain hidden states for simulating future
experience \citep{ha2018worldmodels}. PlaNet and Dreamer combine
recurrent latent dynamics with planning or imagined behavior learning
\citep{hafner2019planet,hafner2020dreamer,hafner2021dreamerv2,
hafner2023dreamerv3,hafner2025dreamer4}, while
MuZero and TD-MPC2 learn latent transition models for search and
model-predictive control
\citep{schrittwieser2020muzero,hansen2024tdmpc2}. Recent work has also
studied policy-driven model adaptation for robust offline model-based
reinforcement learning \citep{chen2025policy} and causal latent
structures for intervention-aware counterfactual dynamics
\citep{ding2026causalvae}. Reconstruction-free models such as DINO-WM,
PLDM, and LeWM further use predicted visual representations directly
for goal-conditioned planning
\citep{zhou2024dinowm,sobal2025pldm,maes2026lewm}. These approaches vary in their representation learning objectives,
dynamics structures, and uses of predicted states. Our focus is more
specific: the representation recursively propagated when a one-step
latent transition is composed over a planning horizon.

\paragraph{Predictive representation learning.}
Joint-Embedding Predictive Architectures learn representations by
predicting target embeddings instead of reconstructing observations.
I-JEPA and V-JEPA establish this approach for images and videos
\citep{assran2023ijepa,bardes2024vjepa}, while Self-Predictive
Representations learn action-conditioned transitions toward future
latent targets \citep{schwarzer2021spr}. DINO-WM predicts features from
a frozen visual encoder, whereas PLDM and LeWM jointly learn the visual
representation and latent dynamics
\citep{zhou2024dinowm,sobal2025pldm,maes2026lewm}. This line of work
primarily determines the latent space and the targets against which
future representations are trained. SRD retains these backbone-specific
choices, including the encoder architecture, target construction, goal
representation, and planner-side scoring procedure.

\paragraph{Multi-step prediction and rollout objectives.}
Autoregressive sequence models can suffer from a mismatch between
training on observed inputs and inference on their own predictions
\citep{bengio2015scheduled}. In learned dynamics, composing imperfect
one-step transitions can propagate local errors, motivating
self-correcting, short, or uncertainty-aware rollouts
\citep{talvitie2017selfcorrecting,janner2019mbpo}. One-step prediction
accuracy may also be misaligned with downstream control performance
\citep{lambert2020objective}. Multi-step objectives such as latent
overshooting and self-predictive learning therefore supervise
representations farther into the future
\citep{hafner2019planet,schwarzer2021spr}. More recent
reconstruction-free methods attach multi-horizon supervision to an
autoregressive predictor
\citep{li2026rcaux,rao2026skyjepa}. These methods primarily extend the supervision horizon while retaining
planner-facing latent predictions as the recursively propagated inputs
of the rollout. SRD changes this rollout carrier: it advances a
hidden state through the action sequence and obtains
planner-facing latent predictions through a separate readout. The
multi-step objective then supervises the readout associated with every
state in the resulting hidden state trajectory.

\section{Preliminaries}
\label{sec:preliminaries}

\subsection{Goal-Conditioned Latent Planning}
\label{sec:problem_formulation}

At time $t$, the planner receives a current observation $o_t$, a goal
observation $o_g$, and a candidate action sequence of planning horizon
$H$,
\begin{equation}
a_{t:t+H-1}
=
(a_t,\ldots,a_{t+H-1}),
\end{equation}
where $a_{t+k}$ denotes the action applied at rollout step $k$.

The visual encoder $f_\theta$ maps the current and goal observations to
latent representations,
\begin{equation}
z_t=f_\theta(o_t),
\qquad
z_g=f_\theta(o_g).
\end{equation}
We use $z_t$ to
denote the latent representation available to the rollout predictor at
time $t$.

For the future observations associated with the candidate action
sequence, the original backbone constructs a target latent trajectory
\begin{equation}
z^{\mathrm{tgt}}_{t+1:t+H}
=
\left(
z^{\mathrm{tgt}}_{t+1},
\ldots,
z^{\mathrm{tgt}}_{t+H}
\right),
\end{equation}
using either stop-gradient representations or a target encoder. Given
$z_t$ and $a_{t:t+H-1}$, the rollout model predicts
\begin{equation}
\hat z_{t+1:t+H}
=
\left(
\hat z_{t+1},
\ldots,
\hat z_{t+H}
\right).
\end{equation}
The unchanged downstream planner scores the predicted latent trajectory
with respect to the goal representation $z_g$ and uses the resulting
costs to select actions.

\subsection{Autoregressive Latent Rollout}
\label{sec:ar_rollout}

A standard autoregressive (AR) latent world model learns an
action-conditioned one-step predictor $P_\phi$,
\begin{equation}
\hat z_{t+1}
=
P_\phi(z_t,a_t),
\end{equation}
and constructs a planning trajectory by recursively applying the same
predictor:
\begin{equation}
\hat z_{t+k+1}
=
P_\phi(\hat z_{t+k},a_{t+k}),
\qquad
k=1,\ldots,H-1.
\end{equation}
The resulting rollout is therefore a chain of predicted latent
representations. Each $\hat z_{t+k}$ serves two interfaces: it is a
planner-facing readout used for supervision and goal-conditioned
scoring, and it is also the input to the subsequent transition. We
refer to this shared interface as \emph{state--readout coupling}.

\subsection{Error Feedback under State--Readout Coupling}
\label{sec:error_feedback}

To characterize the resulting feedback path, let
\begin{equation}
e_k
=
\hat z_{t+k}
-
z^{\mathrm{tgt}}_{t+k}
\end{equation}
denote the latent readout error at rollout step $k$. Since
\begin{equation}
\hat z_{t+k}
=
z^{\mathrm{tgt}}_{t+k}+e_k,
\end{equation}
the next prediction can be expressed as
\begin{equation}
\hat z_{t+k+1}
=
P_\phi\!\left(
z^{\mathrm{tgt}}_{t+k}+e_k,
a_{t+k}
\right).
\end{equation}
A first-order expansion of the predictor around the target latent gives
\begin{equation}
e_{k+1}
\approx
J_k e_k+\epsilon_k,
\end{equation}
where
\begin{equation}
J_k
=
\left.
\frac{\partial P_\phi(z,a_{t+k})}{\partial z}
\right|_{z=z^{\mathrm{tgt}}_{t+k}}
\end{equation}
is the predictor Jacobian evaluated at the target latent, and
\begin{equation}
\epsilon_k
=
P_\phi\!\left(
z^{\mathrm{tgt}}_{t+k},
a_{t+k}
\right)
-
z^{\mathrm{tgt}}_{t+k+1}
\end{equation}
is the local transition error obtained when the predictor receives the
target latent as input.

Thus, the previous latent readout error is an explicit input to the next
transition and is transformed by the subsequent predictor Jacobian.
Across multiple rollout steps, this creates a direct computational path
through which intermediate readout errors can influence later
predictions. This relation identifies the direct feedback mechanism induced by
state--readout coupling, whose effect depends on the local predictor
Jacobians and transition errors.

\section{Methodology}
\label{sec:method}

\subsection{Overview}

Given the current latent representation $z_t$ and candidate action
sequence $a_{t:t+H-1}$, SRD treats the planning-horizon hidden state
trajectory as the native output of the rollout predictor. Starting from
a recurrent state initialized from $z_t$, the predictor advances the
hidden state through the complete action sequence. Finally, a shared
readout maps the resulting hidden state sequence to the latent
trajectory used by the planner.

This formulation aligns three parts of the rollout computation. The
hidden state sequence carries dynamics across the horizon, the shared
readout exposes planner-facing predictions at every step, and the
prediction objective supervises the complete readout trajectory. All
other components, including the encoder architecture, latent space,
candidate action generation, goal cost, CEM planner, execution
protocol, and replanning loop, remain unchanged.

\subsection{State--Readout Decoupling}
\label{sec:srd_rollout}

SRD uses a separate recurrent hidden state as the recurrent carrier. A learned
initializer maps the current latent representation to the initial
hidden state:
\begin{equation}
h^{\mathrm{init}}=g_\phi(z_t),
\end{equation}
where $g_\phi$ denotes the state initializer. Each candidate action is
mapped to an action embedding,
\begin{equation}
u_k=e_a(a_{t+k}),
\qquad
k=0,\ldots,H-1, 
\end{equation}
where \(e_a\) is the action encoder. Starting from $h^{\mathrm{init}}$, the transition model advances the
hidden state through the candidate action sequence:
\begin{align}
h_0
&=
F_\phi(h^{\mathrm{init}},u_0),\\
h_k
&=
F_\phi(h_{k-1},u_k),
\qquad
k=1,\ldots,H-1.
\end{align}
A shared readout maps each post-action state to the latent space of the
underlying backbone:
\begin{equation}
\hat z_{t+k+1}
=
R_\phi(h_k),
\qquad
k=0,\ldots,H-1.
\end{equation}

The recurrent transition therefore contains only hidden states and
action embeddings. In particular, $\hat z_{t+k+1}$ does not appear as
an argument of the following transition
$F_\phi(h_k,u_{k+1})$. Latent predictions remain available at every
step for supervision and planner-side goal comparison, but they do not
directly determine later state transitions. This removes the explicit latent readout feedback path identified in
the preceding error feedback analysis.

SRD therefore changes more than the input interface of an otherwise
one-step predictor. Given the complete candidate action sequence, its
native computation produces the state trajectory
$h_{0:H-1}$ and the corresponding latent trajectory
$\hat z_{t+1:t+H}$. The planning horizon is thus part of the predictor's
output structure rather than being constructed only by repeatedly
calling a one-step latent transition.

\subsection{Horizon-Aligned Readout Supervision}
\label{sec:horizon_supervision}

Because the native output of SRD is a planning-horizon state sequence,
the predictor produces one planner-facing latent readout for every state
along that sequence. We supervise the complete readout trajectory using
latent-space mean squared error:
\begin{equation}
\mathcal L_{\mathrm{SRD}}
=
\frac{1}{H}
\sum_{k=1}^{H}
\operatorname{MSE}\!\left(
\hat z_{t+k},
z^{\mathrm{tgt}}_{t+k}
\right).
\end{equation}
SRD replaces the original latent prediction objective while retaining
all backbone-specific anti-collapse and representation-learning
objectives:
\begin{equation}
\mathcal L
=
\mathcal L_{\mathrm{SRD}}
+
\mathcal L_{\mathrm{aux}},
\end{equation}
where $\mathcal L_{\mathrm{aux}}$ denotes the original weighted sum of
the remaining backbone-specific objectives, kept unchanged from LeWM
or PLDM.

$H$ is the native output span of the rollout predictor. This objective differs from attaching
an auxiliary multi-step loss to a one-step autoregressive predictor:
each supervised latent is the readout of a corresponding state in
SRD's native hidden state trajectory. Supervising all readouts anchors
the trajectory to the latent space used by the planner, while the
hidden states remain responsible for carrying dynamics through the
action horizon.

\subsection{Matched Hidden State Rollout Predictor}
\label{sec:gru_predictor}

The SRD interface naturally admits an efficient recurrent realization.
Because only the hidden state is propagated across rollout
steps, the transition model can advance a compact persistent state
instead of repeatedly applying a one-step predictor to its previous
planner-facing output. The GRU can provide a compact implementation
matched to this persistent state interface. We therefore instantiate $F_\phi$ with an
$L_g$-layer GRU, whose hidden state serves as the recurrent carrier of
the SRD rollout. The GRU processes the full action sequence while preserving one
persistent state across the horizon, and the shared readout converts
all post-action states to planner-facing latent predictions. This
structure matches the native SRD computation: the GRU produces the
state trajectory, the readout produces the latent trajectory, and the
horizon-aligned objective supervises that trajectory at every step.

Given the action-embedding sequence
$U_{0:H-1}=e_a(a_{t:t+H-1})$, a sequence-level recurrent evaluation
produces all post-action states and planner-facing latent predictions:
\begin{equation}
\begin{aligned}
h_{0:H-1}
&=
\operatorname{GRU}_\phi
\!\left(
U_{0:H-1},
h^{\mathrm{init}}
\right),\\
\hat z_{t+1:t+H}
&=
R_\phi(h_{0:H-1}).
\end{aligned}
\end{equation}

This realization also makes the computational contrast between the two
rollout formulations explicit. In the original AR implementation, the
one-step Transformer predictor is invoked recursively over the action
sequence, and each planner-facing latent prediction is returned as the
input to the following transition. SRD instead initializes a persistent
hidden state once and advances that state through the complete action
sequence. The shared readout exposes a latent prediction after every
state transition, but these predictions are not returned to the GRU. It changes the representation that carries the rollout:
AR recursively propagates planner-facing latent predictions, whereas
SRD propagates a hidden state trajectory and uses latent
predictions only as readouts. Exact parameter counts and measured evaluation times are
reported in Table~\ref{tab:main_results} and
Figure~\ref{fig:tworoom_long_horizon}(c).

\subsection{Local Transition Supervision}
\label{sec:local_supervision}

We study SRD-AR as an optional variant that supplements horizon-level SRD with \textbf{local one-step} transition supervision.
An auxiliary predictor estimates
\begin{equation}
\hat z^{\mathrm{AR}}_{t+1}
=
P^{\mathrm{AR}}_\psi(z_t,a_t),
\end{equation}
and is trained with
\begin{equation}
\mathcal L_{\mathrm{AR}}
=
\operatorname{MSE}\!\left(
\hat z^{\mathrm{AR}}_{t+1},
z^{\mathrm{tgt}}_{t+1}
\right).
\end{equation}
The resulting training objective is as follows:
\begin{equation}
\mathcal L
=
\mathcal L_{\mathrm{SRD}}
+
\lambda_{\mathrm{AR}}\mathcal L_{\mathrm{AR}}
+
\mathcal L_{\mathrm{aux}},
\end{equation}
where $\lambda_{\mathrm{AR}}$ controls the contribution of the local
transition objective.

At evaluation, SRD-AR uses the same decoupled rollout as SRD;
the auxiliary local transition objective therefore does not
reintroduce latent readout feedback into the test-time rollout.

\section{Experiments}
\label{sec:experiments}
We organize the experiments around three questions:
\begin{enumerate}
    \item Does SRD
    improve goal-conditioned planning relative to autoregressive latent
    rollout?
    \item How do the two rollout formulations behave under the joint
    demands of longer predicted trajectories and more distant goals?
    \item Which parts of SRD---horizon-level supervision, recurrent
    architecture, and the representation used as the rollout
    carrier---account for its observed behavior?
\end{enumerate}

\begin{table*}[t]
\centering
\small
\begin{tabular*}{\textwidth}{@{\extracolsep{\fill}}lllrrrrrr@{}}
\toprule
\textbf{Backbone}
& \textbf{Task}
& \textbf{Method}
& \textbf{Success Rate (\%)}
& $\boldsymbol{\Delta S}$ \textbf{(pp)}
& \textbf{Parameters (M)}
& $\boldsymbol{\Delta P}$ \textbf{(\%)}
& \textbf{Time (s)}
& $\boldsymbol{\Delta T}$ \textbf{(\%)} \\
\midrule

\multirow{12}{*}{\textbf{LeWM}}
& \multirow{3}{*}{TwoRoom}
& AR
& $88.67\pm4.16$
& --
& 18.03
& --
& 25.25
& -- \\

&
& SRD
& $96.00\pm2.00$
& $+7.33$
& \textbf{7.54}
& $\mathbf{-58.2}$
& \textbf{13.75}
& $\mathbf{-45.5}$ \\

&
& SRD-AR
& $\mathbf{97.33\pm1.15}$
& $\mathbf{+8.66}$
& 11.51
& $-36.2$
& 14.42
& $-42.9$ \\

\cmidrule(lr){2-9}

& \multirow{3}{*}{PushT}
& AR
& $\mathbf{94.67\pm3.06}$
& --
& 18.03
& --
& 33.78
& -- \\

&
& SRD
& $87.33\pm2.31$
& $-7.34$
& \textbf{7.69}
& $\mathbf{-57.3}$
& \textbf{17.12}
& $\mathbf{-49.3}$ \\

&
& SRD-AR
& $86.67\pm2.31$
& $-8.00$
& 11.51
& $-36.2$
& 17.93
& $-46.9$ \\

\cmidrule(lr){2-9}

& \multirow{3}{*}{OGB-Cube}
& AR
& $73.33\pm6.11$
& --
& 18.03
& --
& 47.92
& -- \\

&
& SRD
& $76.67\pm1.15$
& $+3.34$
& \textbf{7.69}
& $\mathbf{-57.3}$
& \textbf{36.32}
& $\mathbf{-24.2}$ \\

&
& SRD-AR
& $\mathbf{79.33\pm4.16}$
& $\mathbf{+6.00}$
& 11.51
& $-36.2$
& 37.44
& $-21.9$ \\

\cmidrule(lr){2-9}

& \multirow{3}{*}{Reacher}
& AR
& $81.33\pm4.62$
& --
& 18.03
& --
& 55.58
& -- \\

&
& SRD
& $\mathbf{88.00\pm5.29}$
& $\mathbf{+6.67}$
& \textbf{7.69}
& $\mathbf{-57.3}$
& 27.87
& $-49.9$ \\

&
& SRD-AR
& $87.33\pm4.16$
& $+6.00$
& 11.51
& $-36.2$
& \textbf{26.78}
& $\mathbf{-51.8}$ \\

\midrule

\multirow{12}{*}{\textbf{PLDM}}
& \multirow{3}{*}{TwoRoom}
& AR
& $96.67\pm1.15$
& --
& 18.03
& --
& 33.21
& -- \\

&
& SRD
& $98.00\pm0.00$
& $+1.33$
& \textbf{8.33}
& $\mathbf{-53.8}$
& 12.35
& $-62.8$ \\

&
& SRD-AR
& $\mathbf{99.33\pm1.15}$
& $\mathbf{+2.67}$
& 19.12
& $+6.0$
& \textbf{12.28}
& $\mathbf{-63.0}$ \\

\cmidrule(lr){2-9}

& \multirow{3}{*}{PushT}
& AR
& $78.00\pm5.29$
& --
& 18.03
& --
& 38.32
& -- \\

&
& SRD
& $84.67\pm3.06$
& $+6.67$
& \textbf{8.48}
& $\mathbf{-53.0}$
& 20.00
& $-47.8$ \\

&
& SRD-AR
& $\mathbf{89.33\pm1.15}$
& $\mathbf{+11.33}$
& 19.27
& $+6.9$
& \textbf{18.04}
& $\mathbf{-52.9}$ \\

\cmidrule(lr){2-9}

& \multirow{3}{*}{OGB-Cube}
& AR
& $64.67\pm3.06$
& --
& 18.83
& --
& 49.11
& -- \\

&
& SRD
& $\mathbf{67.33\pm4.16}$
& $\mathbf{+2.67}$
& \textbf{8.48}
& $\mathbf{-55.0}$
& \textbf{33.66}
& $\mathbf{-31.5}$ \\

&
& SRD-AR
& $65.33\pm2.31$
& $+0.67$
& 19.27
& $+2.3$
& 34.19
& $-30.4$ \\

\cmidrule(lr){2-9}

& \multirow{3}{*}{Reacher}
& AR
& $78.00\pm6.00$
& --
& 18.83
& --
& 45.81
& -- \\

&
& SRD
& $\mathbf{78.67\pm1.15}$
& $\mathbf{+0.67}$
& \textbf{8.48}
& $\mathbf{-55.0}$
& 26.65
& $-41.8$ \\

&
& SRD-AR
& $78.00\pm5.29$
& $0.00$
& 19.27
& $+2.3$
& \textbf{26.26}
& $\mathbf{-42.7}$ \\

\bottomrule
\end{tabular*}

\caption{Comparison of autoregressive rollout (AR) and
state-readout decoupling rollout (SRD) across LeWM and PLDM. Boldface marks the
highest success rate, the fewest predictor parameters, or the shortest
evaluation time within each backbone--task setting, together with the
corresponding change relative to AR.}
\label{tab:main_results}
\end{table*}

\subsection{Experimental Setup}
We evaluate on four visual goal-reaching tasks: TwoRoom, PushT, OGB-Cube, and Reacher. These tasks were selected to cover qualitatively different visual dynamics, from navigation to contact-rich and continuous-control settings. We use LeWM \citep{maes2026lewm} and PLDM \citep{sobal2025pldm}, two recent end-to-end joint-embedding world model backbones, to test whether the effect of SRD generalizes across model families.

All methods use the same dataset splits, visual encoder architecture, target
construction, goal representations, planner, and evaluation budget.
Only the rollout predictor and its training objective are changed. Each checkpoint is evaluated for 50 closed-loop
episodes; we report the mean and sample
standard deviation across training seeds. Every model is trained for
10 epochs on the full training set, matching the baseline. SRD and SRD-AR predict the
planning-horizon trajectory with $H_{\mathrm{train}}=5$. The AR
baseline retains the original one-step objective and repeated rollout
protocol of each backbone.

We report goal-reaching success,
rollout predictor parameters, evaluation time, and open-loop latent
prediction error. The long-horizon TwoRoom study uses $H_{\mathrm{eval}}\in\{5,10,15,20\}$, where
$H_{\mathrm{eval}}$ denotes the number of model rollout steps, predicted for each candidate action sequence within a single planning update. We use a frame skip of five, such that each model action is held fixed
for five consecutive environment steps. Thus, one model rollout step
corresponds to five environment steps. Each value of $H_{\mathrm{eval}}$ defines a separate closed-loop evaluation setting. The goal distance is increased consistently with the evaluation horizon
so that longer rollouts correspond to more distant navigation targets.
All other evaluation settings, including the planner, candidate budget,
replanning protocol, and evaluation budget, are held fixed.

\begin{figure*}[t]
\centering
\includegraphics[width=0.93\textwidth]
{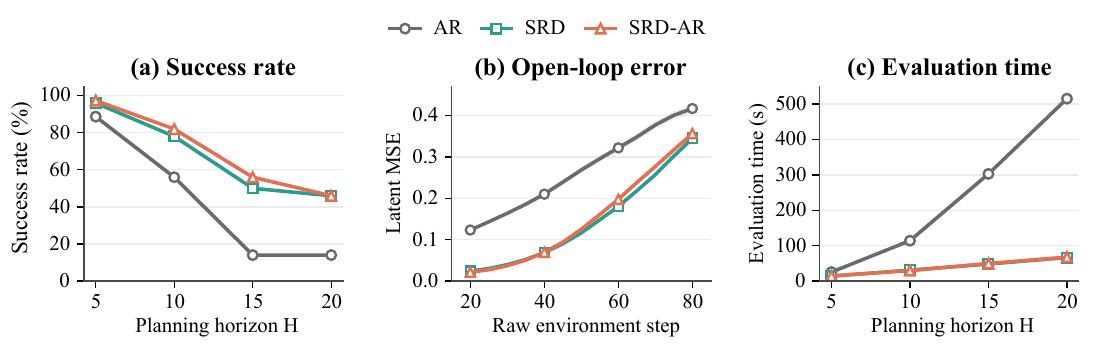}
\caption{
Long-horizon analysis on TwoRoom.
\textbf{(a)} Goal-reaching success rate under different planning
horizons.
\textbf{(b)} Open-loop latent prediction error over raw environment
steps.
\textbf{(c)} Evaluation time under different planning horizons.
}
\label{fig:tworoom_long_horizon}
\end{figure*}

\subsection{Goal-Reaching Performance}
Across the eight backbone--task settings, SRD improves success in
seven while consistently reducing predictor size and evaluation time.

Table~\ref{tab:main_results} compares repeated autoregressive
rollout (AR) with state-readout decoupling rollout (SRD) across two backbones and
four tasks. SRD improves goal-reaching success in seven of the
eight backbone--task settings. Its largest improvement occurs on
LeWM-TwoRoom, where success increases from $88.67\%$ to $96.00\%$, a
gain of $7.33$ percentage points. LeWM-Reacher and PLDM-PushT each
improve by $6.67$ points. On PLDM, SRD improves over AR on all four
tasks, although the gains on TwoRoom and Reacher are comparatively
small at $1.33$ and $0.67$ points, respectively.

LeWM-PushT is the only setting in which SRD underperforms AR:
success decreases from $94.67\%$ to $87.33\%$, a reduction of $7.34$
points. PushT emphasizes precise local contact geometry and object
pose, suggesting that the stability of a horizon-level state rollout
does not always compensate for reduced fidelity in short-range contact
transitions. The contrasting PLDM-PushT result, where SRD improves by
$6.67$ points, further indicates that this trade-off depends on both
the task and the backbone.

SRD-AR adds a one-step transition objective to the decoupled rollout.
It achieves the highest success rate in four of the eight settings:
LeWM-TwoRoom, LeWM-OGB-Cube, PLDM-TwoRoom, and PLDM-PushT. Its largest
gain occurs on PLDM-PushT, where success increases from $78.00\%$ to
$89.33\%$, an improvement of $11.33$ percentage points. SRD-AR also
reaches $99.33\%$ success on PLDM-TwoRoom, the highest absolute success
rate in the table. The auxiliary objective is not uniformly beneficial: SRD remains stronger on LeWM-PushT, LeWM-Reacher, PLDM-OGB-Cube, and PLDM-Reacher. We therefore use SRD as the default, while SRD-AR is an optional extension that may improve success at the cost of additional training parameters and computation.

In addition to its success-rate improvements, SRD consistently
reduces model size and evaluation cost. Its predictor uses
$53.0$--$58.2\%$ fewer parameters than AR across all eight settings,
with the largest reduction on LeWM-TwoRoom. SRD also evaluates faster
in every setting, reducing evaluation time by $24.2$--$62.8\%$ and by
approximately $44\%$ on average. The largest fixed-horizon runtime
reduction occurs on PLDM-TwoRoom, where evaluation time decreases from
$33.21$ to $12.35$ seconds. SRD-AR retains substantial runtime savings,
but its auxiliary predictor increases the parameter count: it remains
smaller than AR for LeWM and becomes slightly larger than AR for PLDM.

\subsection{Long-Horizon Diagnostic on TwoRoom}
As the planning
horizon and goal distance increase jointly, SRD
degrades more slowly than autoregressive rollout. Its widening success
advantage is accompanied by lower open-loop latent error and
substantially slower growth in evaluation time.

We use the LeWM backbone on TwoRoom as a diagnostic setting because its
navigation dynamics avoid contact-induced discontinuities and
fine-grained object-pose transitions. This provides a controlled setting
for examining how the rollout formulations behave in increasingly
difficult long-range planning problems. The evaluation horizon and goal
distance are increased together, while the planner, candidate budget,
replanning protocol, and evaluation budget are held fixed. We use this
protocol as a combined stress test of robustness under the joint demands
of longer predicted trajectories and more distant goals.

\subsubsection{Success Rate.}

Success decreases
for every method as the evaluation horizon and goal distance increase, which is shown in Figure~\ref{fig:tworoom_long_horizon}(a). However, AR degrades substantially faster than SRD and SRD-AR. From $H=5$ to $H=20$, AR success
falls from approximately $88\%$ to $14\%$, whereas SRD decreases from
$96\%$ to $46\%$. SRD-AR follows a similar trend, starting
at approximately $98\%$ and retaining $46\%$ success at the longest
horizon.

The resulting advantage of SRD over AR grows from approximately $8$
percentage points at $H=5$ to $32$ points at $H=20$, and exceeds $30$
points at both $H=15$ and $H=20$. Across all evaluated horizons, SRD degrades more slowly than AR under the combined demands of longer predicted trajectories and more distant goals.

The following open-loop analysis examines whether this widening
closed-loop gap is accompanied by a corresponding difference in latent
prediction quality.

\subsubsection{Open-Loop Latent Error.}
For each model, we initialize the rollout from its ground-truth encoded
context and provide the subsequent action sequence from the held-out
dataset, without incorporating future observations. Since one model
rollout step corresponds to five environment steps, raw step $s=5k$.
We report the mean latent-space MSE across $N$ evaluation trajectories:
\begin{equation}
E_k
=
\frac{1}{N}
\sum_{i=1}^{N}
\operatorname{MSE}\!\left(
\hat z^{(i)}_{t+k},
z^{\mathrm{tgt},(i)}_{t+k}
\right).
\end{equation}

Figure~\ref{fig:tworoom_long_horizon}(b) shows that SRD and SRD-AR maintain lower latent error than AR throughout the measured
open-loop trajectory. The separation is largest around raw step $65$,
where SRD reduces MSE from $0.348$ to $0.218$, a reduction of
$37.3\%$. The gap narrows toward the end of the rollout, but SRD still
reduces terminal MSE from $0.417$ to $0.345$, or $17.2\%$.

The lower open-loop error is consistent with the widening closed-loop
success advantage. SRD remains closer to the target latent trajectory while also retaining higher planning success at longer horizons.

\begin{table*}[t]
\centering
\small
\begin{tabular*}{\textwidth}{
@{\extracolsep{\fill}}
lrrrrrr
@{}
}
\toprule
\textbf{Method}
& \textbf{Success Rate (\%)}
& $\boldsymbol{\Delta S}$ \textbf{(pp)}
& \textbf{Parameters (M)}
& $\boldsymbol{\Delta P}$ \textbf{(\%)}
& \textbf{Time (s)}
& $\boldsymbol{\Delta T}$ \textbf{(\%)} \\
\midrule

AR baseline
& $88.67\pm4.16$
& --
& 18.034
& --
& 25.25
& -- \\

AR-MS
& $88.00\pm2.00$
& $-0.67$
& 18.034
& $0.0$
& 31.98
& $+26.6$ \\

AR-GRU
& $94.00\pm0.00$
& $+5.33$
& 7.577
& $-58.0$
& 17.03
& $-32.6$ \\

SRD-Transformer
& $93.33\pm1.15$
& $+4.67$
& 18.036
& $+0.01$
& 18.58
& $-26.4$ \\

SRD
& $96.00\pm2.00$
& $+7.33$
& \textbf{7.540}
& $\mathbf{-58.2}$
& \textbf{13.75}
& $\mathbf{-45.5}$ \\

SRD-AR
& $\mathbf{97.33\pm1.15}$
& $\mathbf{+8.66}$
& 11.510
& $-36.2$
& 14.42
& $-42.9$ \\

\bottomrule
\end{tabular*}

\caption{Alternative rollout formulations on TwoRoom. The variants retain selected properties of
SRD while changing the representation that is recursively propagated.
Boldface marks the highest success rate, the fewest parameters, and the
shortest evaluation time, together with the corresponding changes
relative to AR.}
\label{tab:ablation}
\end{table*}

\subsubsection{Evaluation Time.}

Figure~\ref{fig:tworoom_long_horizon}(c) shows that the runtime gap
widens rapidly as the rollout horizon increases. At $H=20$, AR requires
$515$ seconds, compared with $68$ seconds for SRD and $66$ seconds for
SRD-AR. The corresponding reductions are $86.8\%$ and $87.2\%$,
respectively. Thus, SRD and SRD-AR remain close in runtime,
while both grow substantially more slowly than the autoregressive
baseline.

This pattern reflects the matched implementations evaluated here. AR
constructs each candidate trajectory by invoking its one-step
Transformer predictor separately at every rollout step. SRD instead
initializes a persistent hidden state once, advances it through the
complete action sequence, and reads out the resulting latent trajectory.
The widening gap therefore reflects both the computation required at
each step and the overhead of repeatedly invoking the AR predictor.

The three diagnostics show a consistent long-horizon
pattern: SRD retains higher planning success, remains closer to the
target latent trajectory in open loop, and grows more slowly in
evaluation cost. The first two observations are consistent with
removing the direct path through which planner-facing latent errors are
returned to later transitions. The runtime result additionally reflects
the structurally matched GRU implementation and the repeated
Transformer calls used by the AR baseline. 

\subsection{Ablation Analysis}
\label{sec:ablation}

Table~\ref{tab:ablation} separates three components of SRD:
horizon-level supervision, recurrent architecture, and the
representation used as the rollout carrier. In this TwoRoom setting,
no isolated modification reproduces the complete SRD result.

Adding multi-step supervision alone has little effect. AR-MS retains
the autoregressive latent rollout and achieves $88.00\%$ success,
compared with $88.67\%$ for AR, while increasing evaluation time.
Horizon-level supervision therefore does not account for the SRD gain
when planner-facing latent predictions continue to carry the rollout
dynamics.

Changing either the predictor architecture or the rollout carrier
recovers part of the improvement. AR-GRU retains latent feedback but
raises success to $94.00\%$ and reduces evaluation time by $32.6\%$.
SRD-Transformer instead preserves the decoupled hidden state rollout
and reaches $93.33\%$ success with approximately the same parameter
count as AR. These two variants show that both recurrent prediction and
the choice of rollout carrier contribute, while neither alone matches
the complete SRD configuration.

The complete GRU-based SRD combines a persistent hidden state rollout,
horizon-aligned readout supervision, and a recurrent predictor matched
to that state interface. It reaches $96.00\%$ success while using
$58.2\%$ fewer predictor parameters and $45.5\%$ less evaluation time
than AR. SRD-AR further increases success to $97.33\%$ by adding local
one-step supervision, but introduces additional training-time
parameters. We therefore use SRD as the default configuration and treat
SRD-AR as an optional extension.

\section{Conclusion}

We propose State--Readout Decoupling (SRD), which replaces autoregressive latent rollout with a planning-horizon hidden state trajectory and generates planner-facing latent predictions through a separate readout, preventing predicted latents from being directly reused in subsequent transitions. With a structurally matched GRU predictor and horizon-aligned supervision, SRD achieves higher goal-reaching success in seven of eight LeWM and PLDM settings, uses substantially fewer predictor parameters, reduces evaluation time, and degrades more slowly under long-horizon planning. These results support organizing reconstruction-free latent world models around horizon-level hidden state rollout rather than recursively propagated latent predictions.

\section*{Acknowledgments}
This work is supported, in part, by the National Natural Science Foundation of China under Grant No.~62603568, and the HK UGC Early Career Scheme under Grant No.~HKU 27205826. We also thank INFIFORCE for providing the computing resources.

\bibliography{aaai2027}
\end{document}